\documentclass[runningheads]{llncs}

\usepackage[T1]{fontenc}
\usepackage{graphicx}
\usepackage{amsmath,amssymb}
\usepackage{booktabs}
\usepackage{xcolor}
\usepackage{placeins}
\usepackage[hidelinks]{hyperref}

\begin{document}

\title{Anatomical Redundancy as a Label-Free Signal\\
for Calibrating Mammography AI Across Sites}
\titlerunning{Anatomical Redundancy for Label-Free Calibration}
\author{Parham Shafie\inst{1} \and
Oscar Meruvia-Pastor\inst{1} \and
Edward Kendall\inst{2} \and
Matthew Hamilton\inst{1}}
\authorrunning{P. Shafie et al.}
\institute{Department of Computer Science, Memorial University of Newfoundland, St.\ John's, NL, Canada \and
Division of Biomedical Sciences, Faculty of Medicine, Memorial University of Newfoundland, St.\ John's, NL, Canada}
\maketitle

\begin{abstract}
Mammography AI can rank cases well after a change in scanner, image processing or screening programme, yet its predicted cancer risks become miscalibrated, and recalibration normally needs years of follow-up. Every screening examination carries a label-free signal for it. Each breast is imaged in craniocaudal and mediolateral-oblique views, and when a new domain makes scores more extreme, the gap between a breast's two scores grows by the same factor. Centered Disagreement-Matched Temperature (cDMT) turns this gap into one rescaling factor that corrects confidence without changing case ranking. We prove that, under stated assumptions, cDMT recovers the true change in score scale and, unlike matching the spread of scores, is unaffected by breast-specific effects. cDMT-Bi adds a comparison with the opposite breast. Across seven real shifts (47 runs), cDMT improved calibration in every domain, and cDMT-Bi gave the best calibration and significantly better detection than cDMT, without target labels or retraining.

\keywords{Mammography \and Confidence calibration \and Domain shift \and Label-free adaptation \and Bilateral comparison}
\end{abstract}
% =====================================================================
\section{Introduction}
\label{sec:intro}

A model that predicts the probability of cancer has two different qualities. \emph{Discrimination} is its ability to rank women with cancer above women without it, measured by the AUC. \emph{Confidence calibration} is whether its predicted probabilities mean what they say. Among women given a predicted risk of 5\%, about 5\% should prove to have cancer, and among those given 30\%, about 30\%. A well-discriminating model can still be overconfident, giving probabilities that are too extreme, or underconfident, giving probabilities that are too cautious. Calibration does not change which women are ranked highest. It changes how much each score can be trusted, so that a fixed threshold flags the intended number of women and a reported risk means what it says. Mammography AI often loses calibration when moved to a new site, even when it still discriminates well. In a study of 55,916 screening attendees, de Vries et al.~\cite{devries2023mammography} found that a commercial AI system would have recalled 48.3\% of examinations at its predefined threshold at a new site. Local threshold calibration reduced this to 13.0\%, and a software upgrade of the mammography equipment roughly tripled the recall rate.

This matters because AI-supported screening uses model scores to decide which examinations are prioritized for review~\cite{lang2023masai,hernstrom2025masai}, and scanner, image processing, protocol and population all differ across sites~\cite{devries2023mammography,schurz2025vaib,wang2020inconsistent}. Good detection does not guarantee reliable probabilities~\cite{vancalster2019calibration,ovadia2019can}. Recalibrating with local data is difficult, because screening cancers are rare and a negative examination needs follow-up before its outcome is known. We therefore ask whether this drift can be corrected without local cancer labels and without changing the image model.

\begin{figure}[t]
\centering
\includegraphics[width=0.9\textwidth]{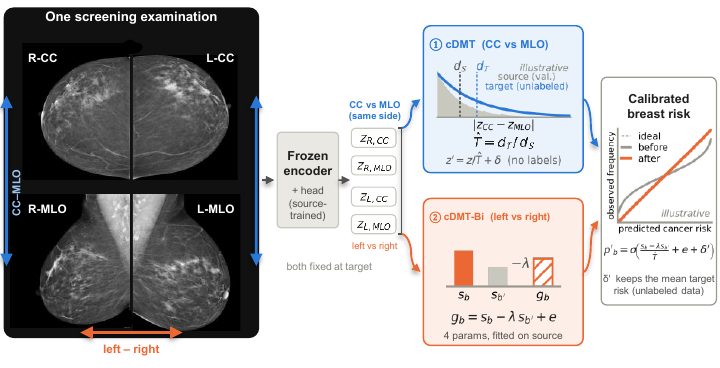}
\caption{Method overview. A frozen model gives one logit for each of the four views of an examination.
(1)~cDMT compares the CC and MLO logits of the same breast. A larger typical gap in the target domain than in the source means more extreme scores, and the ratio of the two gaps gives the temperature $\hat T$, which rescales every logit.
(2)~cDMT-Bi also compares each breast with the opposite breast, using four fusion parameters fitted on source data.
No cancer labels from the target domain are used. Small plots are illustrative.}
\label{fig:method}
\end{figure}

Screening mammography offers an unused source of information. Each breast is imaged twice, from above (CC) and at an angle from the side (MLO). Both images show the same tissue, so a model's two scores for one breast should be similar. Suppose a new scanner makes all scores more extreme, for example doubling every \emph{logit} (the model's raw score before it is turned into a probability). Then the typical gap between the CC and MLO scores of the same breast also doubles. Comparing this gap at the training site and at the new site therefore shows how much the scores were stretched, without knowing who has cancer. A simpler alternative is to compare how spread out the scores are across women. The two signals differ in an important way. The spread across women also reflects how breasts differ from one another, for example in density, whereas such effects are shared by the two views of one breast and cancel out when one score is subtracted from the other. The opposite breast is a second within-patient reference, which radiologists use to detect asymmetry~\cite{dorsi2013birads}. Our contributions are as follows (Fig.~\ref{fig:method}).
\begin{itemize}
\item \textbf{A new label-free calibration signal.} To our knowledge, cDMT is the first post-hoc method to estimate a domain-level calibration temperature from the anatomical redundancy within screening examinations. It has no hyperparameters and needs no target labels or retraining.
\item \textbf{Theory of when and why it works.} cDMT recovers the true change in score scale, is unaffected by breast-specific effects that bias spread matching, and fails in a predictable way when view-specific noise changes.
\item \textbf{cDMT-Bi, with complementary roles for the two comparisons.} Matched controls show that the opposite breast improves the ranking of risk, while same-breast pairing sets the confidence.
\item \textbf{Evidence on real and controlled shifts.} We evaluate seven real shifts and confirm the mechanism with a shuffled-pairing control, prevalence resampling and synthetic shifts with a known answer.
\end{itemize}

% =====================================================================
\section{Related Work}
\label{sec:related}

\paragraph{Calibration under distribution shift.}
Temperature scaling~\cite{guo2017calibration} and focal-loss training~\cite{lin2017focal,mukhoti2020calibrating} improve calibration at the training site, but the gains may not persist under shift~\cite{ovadia2019can,tomani2021posthoc}. In mammography, scanner and software changes alter score distributions even when discrimination is stable~\cite{devries2023mammography,roschewitz2023automatic}, dataset signatures persist after harmonization~\cite{hajishafiezahramini2026shortcuts}, and threshold-aware training is a complementary strategy~\cite{hajishafiezahramini2026trust}.

\paragraph{Adaptation without target labels.}
Importance weighting~\cite{park2020calibrated}, surrogate or synthetic target supervision~\cite{mozafari2019uts,hu2024pseudocal} and multi-domain temperature scaling~\cite{yu2022mdts} need covariate-shift assumptions, constructed labels or several labeled domains, and entropy-minimizing test-time adaptation can make overconfident predictions worse~\cite{wang2021tent,yoon2024ctpt}. Closest to our setting, Unsupervised Prediction Alignment~\cite{roschewitz2023automatic} matches source and target score distributions after scanner changes, but assumes comparable prevalence and preserved discrimination.

\paragraph{Agreement and anatomy.}
Disagreement between independently trained models estimates test error~\cite{jiang2022assessing} and performance under shift~\cite{baek2022agreement}, and multi-view mammography models combine CC, MLO and contralateral views to improve detection~\cite{wu2020deep,mckinney2020international,liu2022actlike,manigrasso2025multiview}. Closest to our idea, CEI-Net treats conflict between CC and MLO predictions inside a trained network as evidence of case-level uncertainty~\cite{ahmed2026views}, and CARD turns disagreement between two diffusion models into a test-time temperature for segmentation~\cite{dai2026card}. Neither estimates how a whole domain has shifted. Whether the typical gap between two views of the same breast can identify a domain-level change in score scale, post hoc and without labels, and whether this pairing adds anything beyond matching the spread of scores, has not been studied.

% =====================================================================
\section{Materials and Methods}
\label{sec:method}

\subsection{Datasets, domains and model}
\label{sec:data}
We used the public training partition of the RSNA dataset~\cite{Trivedi2026-bz}, 11,913 screening examinations (one per woman, 54,706 images) from two sites, one in the USA and one in Australia, including 486 cancer-positive examinations. The Newfoundland and Labrador Breast Screening (NLBS) dataset~\cite{Kendall2025NLBS,Kendall2025NLBSdataset} contains 26,988 images from 5,997 screening cases, including 149 cancer-positive cases. Only breasts with both CC and MLO views were included. Images were read from DICOM (modality/VOI LUTs, MONOCHROME1 inversion), normalized to $[0,1]$, cropped to the breast and resized with preserved aspect ratio.

The \emph{source} is the labeled domain on which the model is trained and all parameters are fitted, and the \emph{target} is a new domain whose labels are used only for evaluation. A domain is a site, a scanner or a screening programme. We evaluated seven source$\rightarrow$target shifts, namely RSNA site~1$\rightarrow$2 and 2$\rightarrow$1, four leave-one-machine-out shifts in which the target is one RSNA machine (49, 48, 29, 21) and the source the remaining RSNA machines, excluding patients imaged on more than one machine, 
and RSNA$\rightarrow$NLBS, an independent screening programme. Breast and cancer counts for each domain are given in Table~\ref{tab:main}.

We used the frozen EfficientNet-B5 image encoder of Mammo-CLIP~\cite{ghosh2024mammoclip}, a mammography-specific model pretrained on UPMC and VinDr-Mammo images that do not overlap with our datasets, and trained only a small classification head (layer normalization, dropout $p=0.3$, linear layer, AdamW, learning rate $3\times10^{-5}$, weight decay $10^{-4}$, batch size 80, 20 epochs) on 80\% of the source patients. Our aim is not to maximize detection but to test whether paired views can correct confidence after a site change. Because cDMT uses only the model's outputs, it applies unchanged to any image model, and the frozen encoder ensures that differences between methods come from calibration alone. The other 20\% of source patients formed the \emph{source validation set}, used for all source-fitted quantities. Target patients were split equally, by patient and stratified by cancer status, into an \emph{adaptation set} (used without labels to estimate target statistics) and a \emph{scoring set} (used only to compute metrics). Each seed redraws the splits and retrains the head. 
We used five seeds per site shift, three per machine shift, and five seeds $\times$ five target splits for NLBS (47 runs).

For breast $b$, the model gives a logit for each view, $z_{b,\mathrm{CC}}$ and $z_{b,\mathrm{MLO}}$, which the sigmoid $\sigma$ turns into probabilities. The baseline breast risk is the mean of the two probabilities.

\subsection{Calibration from the gap between two views (cDMT)}
\label{sec:cdmt}\label{sec:ts}
Temperature scaling divides every logit by one number $T>0$. A value $T>1$ moves probabilities towards 0.5 (less extreme), and $T<1$ makes them more extreme. $T$ is usually fitted on labeled data~\cite{guo2017calibration}, so a value fitted at the source cannot follow a change at the target. cDMT estimates $T$ from unlabeled target examinations instead. In words, it measures how far apart the CC and MLO scores of the same breast typically are at the source and at the target, and takes the ratio. Formally, with view gap $\Delta_b=z_{b,\mathrm{CC}}-z_{b,\mathrm{MLO}}$,
\begin{equation}
d_{\mathcal{S}}=\frac{1}{n_{\mathcal{S}}}\sum_{b\in\mathcal{B}_{\mathcal{S}}}|\Delta_b|,\qquad
d_{\mathcal{T}}=\frac{1}{n_{\mathcal{T}}}\sum_{b\in\mathcal{B}_{\mathcal{T}}}|\Delta_b|,\qquad
\hat{T}=\frac{d_{\mathcal{T}}}{d_{\mathcal{S}}},
\label{eq:T}
\end{equation}
where $d_{\mathcal S}$ averages over the $n_{\mathcal S}$ breasts of the source validation set and $d_{\mathcal T}$ over the $n_{\mathcal T}$ breasts of the target adaptation set. The absolute value prevents positive and negative gaps from cancelling.

Rescaling also changes the average predicted risk. The view gap carries no information about how common cancer is at the target, so we keep the average risk unchanged. An offset $\delta$, found by bisection, restores the baseline mean predicted risk on the adaptation set,
\begin{equation}
z'=\frac{z}{\hat{T}}+\delta,\qquad\text{with}\quad
\frac{1}{N}\sum_{i=1}^{N}\sigma\!\left(\frac{z_i}{\hat{T}}+\delta\right)=\frac{1}{N}\sum_{i=1}^{N}\sigma(z_i),
\label{eq:cdmt}
\end{equation}
over the $N$ view logits of the adaptation set. This avoids an unsupported change in average risk but also keeps any error the baseline average already has. $\hat T$ and $\delta$ are estimated on the adaptation set and applied to the scoring set. No target labels are used, and the model is not changed. In practice, the source gap $d_{\mathcal S}$ is computed once for the model. At each new deployment setting, such as a new site, scanner or software version, $\hat T$ and $\delta$ are computed once from a batch of unlabeled examinations from that setting. The same correction is then applied to every examination acquired in that setting.

\subsection{When and why cDMT works}
\label{sec:theory}
Let $z$ be a logit on the source scale, and assume
(A1) the source model is calibrated, $P(y{=}1\mid z)=\sigma(z)$, in both domains,
(A2) the target model outputs $\tilde z=az+c$ for every view, a common stretch $a>0$ and shift $c$, and
(A3) the typical gap between two views of the same breast, on the source scale, is the same in both domains.
(A2) is a first-order model of an acquisition change. (A3) concerns the underlying gap, not the observed one, so an underlying gap of 0.5 is observed as 1.0 when $a=2$.

\begin{proposition}
\label{prop:main}
Under (A1)--(A3), $\hat T$ recovers the true stretch $a$. With patients sampled independently, $\hat T\xrightarrow{p}a$ as $n_{\mathcal S},n_{\mathcal T}\to\infty$, and $a$ is the multiplicative part of the ideal correction $(\tilde z-c)/a$.
\end{proposition}
\begin{proof}
The shift $c$ cancels in the view gap, $\tilde\Delta_b=(az_{b,\mathrm{CC}}+c)-(az_{b,\mathrm{MLO}}+c)=a\Delta_b$. By the law of large numbers, $d_{\mathcal T}\to a\,\mathbb{E}_{\mathcal T}|\Delta_b|$ and $d_{\mathcal S}\to\mathbb{E}_{\mathcal S}|\Delta_b|$, and by (A3) their ratio tends to $a$.
\qed
\end{proof}

\noindent If the underlying gap changes by a factor $\rho$, then $\hat T\to a\rho$. The shift $c$ and prevalence changes cannot be recovered from the view gap, so the centering offset is not guaranteed to correct them. Under (A1)--(A2), regressing $y$ on the target logit gives slope $1/a$, which defines the label-based reference temperature in Sec.~\ref{sec:evaluation}. Spread matching also cancels a common shift and scales with $a$, so Proposition~\ref{prop:main} alone does not favour cDMT over SDT. The two differ when breast-specific effects are present.

The second result explains why pairing views \emph{of the same breast} matters. Real logits also contain effects specific to each breast, such as density or positioning, shared by both of its views. Let $\bar z_b$ be the mean of the two view logits, and $r$ the ratio of the mean view gap in cancer to non-cancer breasts.

\begin{proposition}
\label{prop:offsets}
(i)~Breast-specific effects do not bias cDMT but do bias spread matching. If $\tilde z_{b,v}=az_{b,v}+c+c_b$, where $c_b$ is shared by both views of breast $b$, independent of $z$ and has variance $\sigma_b^2$, then $\hat T\xrightarrow{p}a$ under (A3), whereas $\mathrm{sd}_{\mathcal T}(\bar z)/\mathrm{sd}_{\mathcal S}(\bar z)$ tends to $a\sqrt{1+\sigma_b^2/(a^2\sigma_{\mathcal S}^2)}>a$ when the underlying spread $\sigma_{\mathcal S}^2$ is unchanged.
(ii)~Prevalence moves cDMT only through $r$. If the prevalence of cancer breasts changes from $\pi$ to $\pi'$, $\log\hat T$ changes by $\log\{(1+\pi'(r-1))/(1+\pi(r-1))\}$, close to zero when $r$ is close to one.
\end{proposition}
\begin{proof}
(i)~$c_b$ is the same in both views, so it cancels in $\tilde\Delta_b$, but it adds variance across breasts, $\mathrm{Var}(a\bar z_b+c+c_b)=a^2\sigma_{\mathcal S}^2+\sigma_b^2$. (ii)~The mean gap over the mixture is $(1-\pi)\mu_0+\pi\mu_1=\mu_0\{1+\pi(r-1)\}$, with class means $\mu_0,\mu_1$.
\qed
\end{proof}

\noindent Pairing the CC score of one breast with the MLO score of a \emph{different} breast leaves $c_b-c_{b'}$ in the gap, so such shuffled pairing should behave like spread matching.

\subsection{Adding the opposite breast (cDMT-Bi)}
\label{sec:bi}
cDMT-Bi adds the comparison radiologists make between left and right breasts. The two view logits are combined into a breast score $s_b=w_{\mathrm{CC}}z_{b,\mathrm{CC}}+w_{\mathrm{MLO}}z_{b,\mathrm{MLO}}$, and the opposite breast $b'$ is subtracted in part,
\begin{equation}
g_b=s_b-\lambda s_{b'}+e,
\label{eq:fusion}
\end{equation}
where $\lambda$ sets how much of the opposite breast is subtracted and $e$ is an intercept. The four parameters $(w_{\mathrm{CC}},w_{\mathrm{MLO}},\lambda,e)$ are fitted once by logistic regression on the labeled source validation set and then kept fixed. If the opposite breast is missing, its score $s_{b'}$ is replaced by the average source score. At the target, the logits are divided by the cDMT temperature, and an offset $\delta'$ restores the baseline mean breast risk on the adaptation set, giving $p_b=\sigma\big((s_b-\lambda s_{b'})/\hat T+e+\delta'\big)$. After centering, only $e+\delta'$ matters, so $e$ has no separate effect at the target. Dividing by $\hat T>0$ preserves the order of the fused scores, so any change in AUC comes from fusion and the temperature changes only confidence. (For cDMT itself, AUC changed by at most 0.001.)

\subsection{Comparison methods and controls}
\label{sec:baselines}
All methods use the same frozen encoder and, except Focal + TS, the same cross-entropy head.
(i)~\emph{Uncalibrated}, with no post-hoc calibration.
(ii)~\emph{TS}, temperature scaling fitted on labeled source data and applied unchanged at the target~\cite{guo2017calibration}.
(iii)~\emph{Focal + TS}, a focal-loss head ($\gamma=3$) with source-fitted TS~\cite{lin2017focal,mukhoti2020calibrating}.
(iv)~\emph{SDT} (standard-deviation temperature), a label-free temperature equal to the ratio of the spread (standard deviation) of breast logits at the target and source, with the same centering as cDMT. 
SDT uses differences \emph{between} women, cDMT differences \emph{within} a breast.
(v)~\emph{cDMT} and (vi)~\emph{cDMT-Bi}.

Four controls each remove one ingredient. (a)~\emph{Shuffled-cDMT} pairs each CC logit with the MLO logit of a random other breast, so only the anatomical pairing is lost. For cDMT-Bi, keeping its fitted parameters unless stated, (b)~$\lambda=0$ removes the opposite breast (weights and intercept refitted), (c)~\emph{SDT-Bi} replaces $\hat T$ by the SDT temperature, and (d)~$T=1$ removes the temperature.

\subsection{Evaluation}
\label{sec:evaluation}
Metrics were computed per breast on the scoring sets. Calibration was measured by expected calibration error (ECE, the average gap between predicted risk and observed cancer frequency over 15 groups of equal size), negative log-likelihood (NLL) and calibration slope (1 is ideal, below 1 means overly extreme and above 1 too cautious probabilities)~\cite{nixon2019measuring,kumar2019verified,cox1958two,vancalster2019calibration}. Detection was measured by AUC (the probability that a cancer breast scores above a non-cancer breast) and sensitivity at 90\% specificity (Sens@90), with the threshold set on each scoring set, so Sens@90 does not test the transfer of a clinical threshold. \emph{Pooled} results average runs within each domain and then the seven domains equally.

Uncertainty was estimated with a patient-level Poisson bootstrap~\cite{efron1993bootstrap} (1,000 replicates), keeping both breasts of a patient together and sharing weights across runs of a domain, with predictions held fixed. 
Differences are reported with 95\% confidence intervals (CIs), and a CI excluding zero (two-sided $\alpha=0.05$) is called significant. The pooled AUC difference between cDMT-Bi and cDMT was the prespecified primary endpoint for fusion. As a label-based reference temperature, $T^\ast=1/\beta$, with $\beta$ the calibration slope of the uncalibrated breast logit on each scoring set.

Three controlled analyses test the mechanism. We compared the mean view gap in cancer and non-cancer breasts. We resampled each adaptation set by patient to 0.5, 2 and 4 times its cancer prevalence (50 repeats, fixed size), so that only case mix changes, and recorded the drift $\log\{T(m)/T(1)\}$. In synthetic shifts with a known answer, half of each source validation set was transformed with a known stretch $a\in\{0.5,\dots,3\}$ in three ways, a common shift (S1, $c\in\{-1,0,1\}$), breast-specific offsets (S2, $\sigma_b\in\{0.5,1,2\}$) and added view-specific noise (S3, $\sigma_v\in\{0.25,0.5,1\}$, $\sigma_b=1$), with 20 repeats each, recording the error $\log(\hat T/a)$.

% =====================================================================
\section{Results}
\label{sec:results}

\subsection{Size of the shift}
\label{sec:res-shift}
On held-out source data, the uncalibrated model was approximately calibrated (pooled slope 1.02, ECE $7.43\times10^{-3}$) with AUC 0.743, consistent with (A1). At the targets, pooled ECE rose to $12.45\times10^{-3}$ and AUC fell to 0.682 (Table~\ref{tab:pooled}). The size of the shift varied. ECE did not increase for NLBS, and machine~29 had the largest increase.

\subsection{Calibration on real shifts}
\label{sec:res-cal}
Tables~\ref{tab:main} and~\ref{tab:pooled} summarize the target results. The uncalibrated model gave overly extreme probabilities in the two site transfers and at machines 49 and 29 (slopes 0.45--0.66) and too cautious ones in NLBS (1.37). Temperature scaling fitted at the source increased ECE in every domain, so calibration learned at one site did not transfer.

cDMT reduced ECE relative to the uncalibrated model and TS in all seven domains, and relative to Focal + TS in six. It moved the slope closer to one in all five clearly miscalibrated domains while leaving AUC unchanged. On these uncalibrated logits, cDMT and SDT performed similarly (pooled ECE 11.31 vs.\ 11.53, not significant), and their temperatures were strongly correlated (log-scale $r=0.93$), as expected when a site change mainly stretches all scores. Sec.~\ref{sec:res-mech} shows where they differ.

cDMT-Bi had the lowest pooled ECE ($9.85\times10^{-3}$), 24.6\% below Focal + TS, 20.9\% below the uncalibrated model, 14.6\% below SDT and 12.9\% below cDMT. This is roughly halfway between the uncalibrated target level and the held-out source level. The largest gains over cDMT occurred where the shift was largest, at machine~29 (23.44 to 13.15) and site~2$\rightarrow$1 (14.12 to 7.32). At machines 49, 48 and 21, its ECE was higher than that of cDMT.

\begin{table}[tb]
\centering
\caption{Breast-level results in the seven target domains, averaged over runs. The first two rows give, per run, the number of breasts and, after the slash, the number with cancer, in the source validation and target scoring sets. ECE in $10^{-3}$ (lower is better). A calibration slope of 1 is ideal, below 1 means overly extreme and above 1 too cautious. The AUC of TS and SDT is within 0.001 of Uncalibrated and omitted. S, RSNA site. M, RSNA machine. Best value per domain in bold (descriptive).}
\label{tab:main}
\footnotesize
\setlength{\tabcolsep}{1.7pt}
\begin{tabular}{lcccccccc}
\toprule
 & S1$\rightarrow$S2 & NLBS & M49 & M48 & M29 & M21 & S2$\rightarrow$S1 & Mean \\
\midrule
Source val. & 2326/50 & 4764/98 & 2928/51 & 3936/82 & 3956/83 & 3964/84 & 2438/48 & -- \\
Tgt.\ scoring & 6096/118 & 5916/77 & 4588/117 & 2074/43 & 2022/40 & 2000/37 & 5818/127 & -- \\
\midrule
\multicolumn{9}{l}{\emph{ECE ($10^{-3}$)}}\\
Uncalibrated & 10.25 & 5.55 & 10.30 & 8.34 & 24.58 & 11.65 & 16.49 & 12.45 \\
TS & 10.40 & 5.57 & 10.40 & 8.61 & 25.55 & 11.79 & 16.66 & 12.71 \\
Focal + TS & 10.10 & \textbf{4.41} & 14.38 & 10.71 & 24.47 & 13.03 & 14.38 & 13.07 \\
SDT & 9.03 & 5.10 & 8.58 & 8.37 & 24.30 & \textbf{11.40} & 13.96 & 11.53 \\
cDMT & 8.55 & 5.05 & \textbf{8.54} & \textbf{8.00} & 23.44 & 11.43 & 14.12 & 11.31 \\
cDMT-Bi & \textbf{7.00} & 4.94 & 14.06 & 9.50 & \textbf{13.15} & 12.97 & \textbf{7.32} & \textbf{9.85} \\
\midrule
\multicolumn{9}{l}{\emph{Calibration slope}}\\
Uncalibrated & 0.45 & 1.37 & 0.62 & 1.09 & 0.66 & 0.93 & 0.47 & -- \\
cDMT & 0.52 & 1.03 & 0.74 & 1.18 & 0.93 & 0.78 & 0.59 & -- \\
cDMT-Bi & 0.68 & 0.92 & 0.66 & 1.16 & 0.93 & 0.63 & 1.04 & -- \\
\midrule
\multicolumn{9}{l}{\emph{AUC}}\\
Uncalibrated & 0.621 & 0.759 & 0.671 & 0.762 & 0.651 & 0.671 & 0.639 & 0.682 \\
Focal + TS & \textbf{0.634} & 0.753 & \textbf{0.688} & \textbf{0.774} & \textbf{0.674} & 0.679 & \textbf{0.671} & \textbf{0.696} \\
cDMT & 0.622 & 0.759 & 0.671 & 0.762 & 0.652 & 0.671 & 0.640 & 0.682 \\
cDMT-Bi & 0.625 & \textbf{0.772} & 0.681 & 0.771 & 0.672 & \textbf{0.694} & 0.657 & \textbf{0.696} \\
\bottomrule
\end{tabular}
\end{table}

\begin{table}[tb]
\centering
\caption{Pooled results over the seven target domains (equal weights). ECE and NLL in $10^{-3}$. $|s-1|$ is the distance of the calibration slope from 1, and Sens@90 the sensitivity (\%) at 90\% specificity. Best value per column in bold. The bottom rows are controls that each remove one ingredient of cDMT-Bi. $^\ast$Significantly different from cDMT-Bi (paired bootstrap, two-sided 0.05 level).}
\label{tab:pooled}\label{tab:ablation}
\footnotesize
\setlength{\tabcolsep}{4pt}
\begin{tabular}{lccccc}
\toprule
Method & ECE & NLL & $|s-1|$ & AUC & Sens@90 \\
\midrule
Uncalibrated & 12.45 & 96.53 & 0.33 & 0.682 & 27.9 \\
TS & 12.71 & 96.64 & 0.33 & 0.682 & 27.9 \\
Focal + TS & 13.07 & 96.72 & 0.32 & \textbf{0.696} & 30.3 \\
SDT & 11.53 & 95.88 & 0.26 & 0.682 & 28.2 \\
cDMT & 11.31 & 95.72 & 0.23 & 0.682 & 28.1 \\
cDMT-Bi & \textbf{9.85} & \textbf{95.14} & \textbf{0.20} & \textbf{0.696} & \textbf{31.3} \\
\midrule
\multicolumn{6}{l}{\emph{Controls for cDMT-Bi}}\\
No opposite breast ($\lambda{=}0$) & $12.00^\ast$ & 95.97 & -- & $0.680^\ast$ & $27.8^\ast$ \\
SDT temperature (SDT-Bi) & $12.06^\ast$ & 95.31 & -- & 0.696 & 31.3 \\
No temperature ($T{=}1$) & $13.01^\ast$ & $96.30^\ast$ & -- & 0.696 & 31.3 \\
\bottomrule
\end{tabular}
\end{table}

\begin{figure}[tb]
\centering
\includegraphics[width=0.86\textwidth]{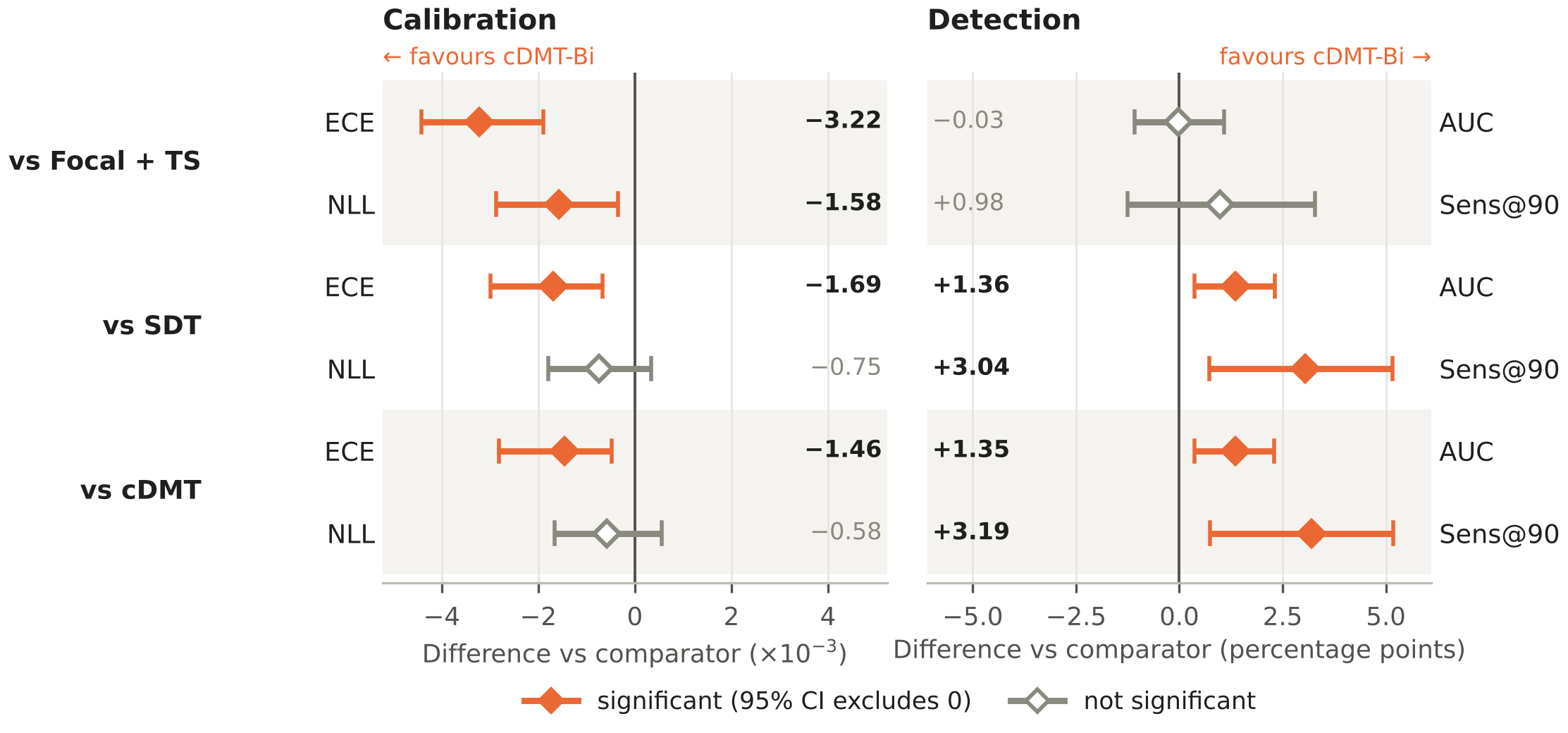}
\caption{Pooled paired differences between cDMT-Bi and Focal + TS, SDT and cDMT, with 95\% patient-level bootstrap CIs. The left panel shows calibration (ECE, NLL, $10^{-3}$), where negative values favour cDMT-Bi, and the right panel detection (AUC, Sens@90, percentage points), where positive values favour cDMT-Bi. Orange marks significance at the two-sided 0.05 level, grey non-significance.}
\label{fig:forest}
\end{figure}

\paragraph{Statistical comparisons.}
In the paired bootstrap (Fig.~\ref{fig:forest}), cDMT-Bi reduced ECE significantly relative to Focal + TS, SDT and cDMT, and NLL relative to Focal + TS. Its NLL differences from SDT and cDMT were not significant. cDMT reduced ECE significantly relative to TS (1.41, CI 0.84--1.62), the uncalibrated model and Focal + TS, but not relative to SDT (0.23, $-0.08$ to 0.47).

\subsection{Detection, and what each ingredient contributes}
\label{sec:res-bi}
cDMT-Bi met the prespecified primary endpoint, raising pooled AUC over cDMT by 0.0135 (95\% CI 0.0037--0.0229) and Sens@90 by 3.19 percentage points (0.75--5.17), with higher AUC in all seven domains. Gains over SDT were similar, and differences from Focal + TS (pooled AUC 0.696 for both) were not significant. The fitted opposite-breast weight $\lambda$ was positive in every domain (0.23--0.49).

The controls in Table~\ref{tab:ablation} separate the two ingredients. \emph{Detection comes from the opposite breast.} Without it ($\lambda=0$), AUC, Sens@90 and ECE did not differ from cDMT, whereas the full fusion improved all three over this control (AUC $+0.016$, CI 0.007--0.024, Sens@90 $+3.5$ points, 1.0--5.4, ECE $-2.15$, $-3.12$ to $-0.98$). \emph{Calibration comes from same-breast pairing.} On the same fused scores, replacing the cDMT temperature by the SDT temperature raised ECE by 2.21 (1.00--3.00) and moved the slope further from one ($-0.089$, $-0.122$ to $-0.059$), and using no temperature raised ECE by 3.16 (1.91--3.94). SDT-Bi did not reduce ECE relative to SDT alone ($+0.54$, $-0.56$ to 1.01), although fusion still raised its AUC ($+0.0136$, 0.0035--0.0202).

\subsection{Temperature recovery}
\label{sec:res-theory}
\begin{figure}[tb]
\centering
\includegraphics[width=0.65\textwidth]{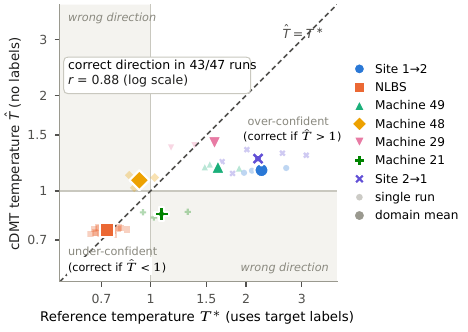}
\caption{Label-free temperature $\hat T$ versus the label-based reference $T^\ast$ (log scales). Small points are runs, large markers domain means, and grey regions mark runs where $\hat T$ and $T^\ast$ point in opposite directions.}
\label{fig:theory}
\end{figure}

The label-free $\hat T$ and the label-based $T^\ast$ pointed in the same direction (both above or both below one) in 43 of 47 runs (Fig.~\ref{fig:theory}, log-scale $r=0.88$). The four exceptions occurred at machines~48 and~21, where the needed correction was smallest ($T^\ast$ 0.92 and 1.08). cDMT underestimated the largest corrections. For the two site transfers the mean estimate was 1.16 and 1.26 against reference values of 2.24 and 2.18.

\subsection{Why the pairing works, in controlled experiments}
\label{sec:res-mech}
\begin{figure}[!t]
\centering
\includegraphics[width=\textwidth]{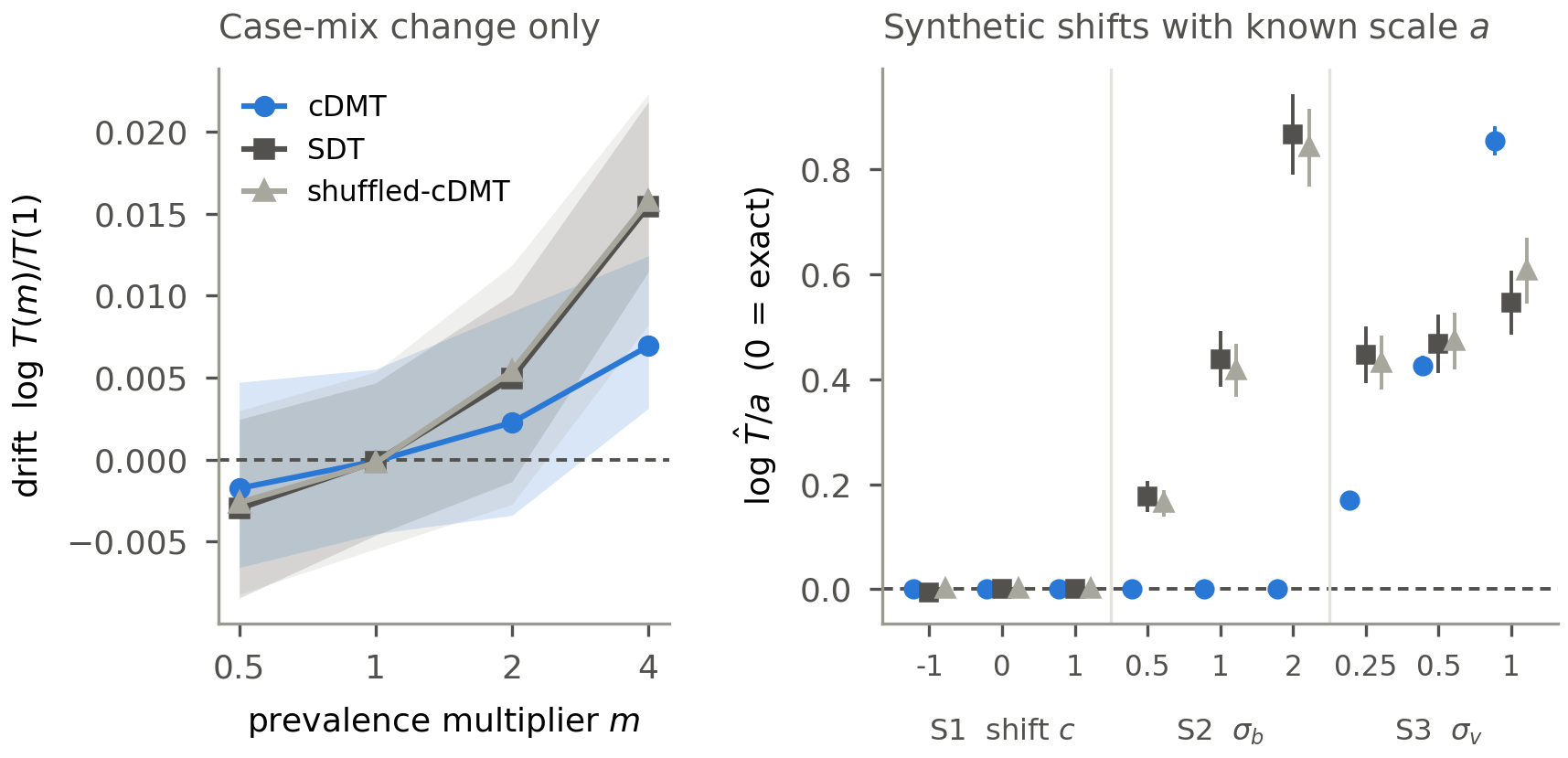}
\caption{Controlled experiments. The left panel shows the drift of the estimated temperature when only cancer prevalence changes, by prevalence multiplier $m$, with bands showing 95\% intervals over repeats. The right panel shows the error $\log(\hat T/a)$ in synthetic shifts with a known stretch $a$ (0 is exact, bars show variation over repeats). S1 adds a common shift $c$, S2 breast-specific offsets with spread $\sigma_b$, and S3 adds view-specific noise $\sigma_v$ to S2. Shuffled-cDMT pairs views from different breasts.}
\label{fig:synth}
\end{figure}
Fig.~\ref{fig:synth} tests the mechanism under conditions where the answer is known. With a common shift (S1), all methods recovered the true stretch $a$ ($|$error$|\le0.007$). With breast-specific offsets (S2), cDMT stayed exact (error 0.0003 at every $\sigma_b$), whereas SDT overestimated $a$ by a factor of 1.2 to 2.4. \emph{The key result is that shuffled-cDMT, identical to cDMT except that the two views come from different breasts, failed in the same way as SDT} (factor 1.18 to 2.32). Once the pairing is broken, cDMT is just another spread-matching method, so its exactness comes entirely from comparing two views of the same breast, as Proposition~\ref{prop:offsets} predicts. The experiment also shows where cDMT fails. View-specific noise (S3) violates (A3) and makes cDMT overestimate $a$ (error 0.17--0.85), more than SDT at the largest noise.

Changing only the prevalence of cancer had little effect on any method (Fig.~\ref{fig:synth}, left). The view gap was slightly larger in cancer than in non-cancer breasts (ratio 1.18, CI 1.12--1.24, at the source and 1.11, 1.05--1.18, at the targets), so cDMT is not perfectly prevalence-invariant. As Proposition~\ref{prop:offsets} predicts, the effect is small at screening prevalence. A fourfold increase changed $\log\hat T$ by 0.007 for cDMT, half the drift of SDT (0.015) and shuffled-cDMT (0.016), and raised the ECE of cDMT only from 11.31 to 11.43.

% =====================================================================
\section{Discussion}
\label{sec:discussion}

\paragraph{What is new.}
This work uses the redundancy built into every screening examination in a new way, as a label-free, domain-level measure of how much a new domain has stretched the model's scores. The theory explains why this measure behaves differently from matching the spread of scores across women. Effects that belong to an individual breast cancel within the breast but not across women. The controlled experiments confirm this directly, since destroying only the pairing turns cDMT into a spread-matching method. On real shifts, the same distinction appears inside cDMT-Bi, where the same-breast temperature calibrated the fused scores significantly better than spread matching. The two anatomical comparisons therefore play complementary roles. The opposite breast improves the ranking of risk, and the second view of the same breast sets the confidence. Together they recovered roughly half of the increase in calibration error caused by the shift, without labels or retraining.

\paragraph{Clinical relevance and model strength.}
The method needs only unlabeled examinations already collected in the new domain and the model's existing outputs, so it could be run after an equipment change before outcomes are known. Better calibration does not find more cancers by itself, but it may make predicted probabilities more reliable to interpret in a new domain, while cDMT-Bi also improves detection. The classifier (AUC 0.74 on held-out source data) was chosen to isolate calibration, not to be clinically competitive, so this is a methodological proof of concept. Benefit for stronger models and at fixed clinical thresholds remains to be shown.

\paragraph{Limitations.}
cDMT underestimated the largest corrections, suggesting departures from (A2) or (A3), and it does not correct additive shifts or prevalence changes. The synthetic experiments verify the theory only under constructed conditions. We evaluated one backbone, two datasets and seven shifts, with few cancers in some scoring sets, and the bootstrap does not link patients shared across RSNA shifts, so pooled intervals may understate uncertainty. Future work should test cDMT with stronger models, calibrate separately by breast density, and use prior screening examinations as a further within-patient reference.
\section{Conclusion}
The two views of each breast provide a label-free signal for recalibrating mammography AI at a new site. Pairing views of the same breast is what makes this signal robust, and adding the opposite breast further improves both calibration and detection.

\FloatBarrier
\bibliographystyle{unsrt}
\bibliography{refs}

\end{document}